\ifdefined\XeTeXrevision\else\pdfoutput=1\fi

\documentclass[conference,a4paper]{IEEEtran}
\IEEEoverridecommandlockouts
\usepackage[a4paper,top=0.75in,bottom=1in,left=0.63in,right=0.63in,
  columnsep=0.25in,headsep=0.25in,footskip=0.5in]{geometry}

\usepackage[T1]{fontenc}
\usepackage[utf8]{inputenc}
\usepackage{amsmath,amssymb,amsfonts,bm}
\usepackage{algorithm}
\usepackage[noend]{algpseudocode}
\usepackage{graphicx}
\usepackage{textcomp}
\usepackage{xcolor}
\usepackage{booktabs}
\usepackage{multirow}
\usepackage{url}
\usepackage{cite}
\usepackage{tikz}
\usetikzlibrary{arrows.meta, shapes.geometric, positioning, calc, fit,
                backgrounds, patterns}
\usepackage{balance}
\usepackage{eso-pic}
\usepackage{hyperref}
\hypersetup{colorlinks=false, pdfborder={0 0 0},
  pdftitle={Marker-Free Infrastructure-Based Localization of Multiple
            Ground Robots with Two Stereo Depth Cameras}}

\newif\ifblind  \blindfalse   
\newif\iffinal  \finaltrue    
\iffinal

\else

\fi

\newcommand{\figref}[1]{Fig.~\ref{#1}}
\newcommand{\tabref}[1]{Table~\ref{#1}}
\newcommand{\secref}[1]{Section~\ref{#1}}
\providecommand{\algref}{}
\renewcommand{\algref}[1]{Algorithm~\ref{#1}}
\newcommand{\vx}{\mathbf{x}}
\newcommand{\vp}{\mathbf{p}}
\newcommand{\vz}{\mathbf{z}}
\newcommand{\vn}{\mathbf{n}}
\newcommand{\vc}{\mathbf{c}}
\newcommand{\vt}{\mathbf{t}}
\newcommand{\mF}{\mathbf{F}}
\newcommand{\mH}{\mathbf{H}}
\newcommand{\mP}{\mathbf{P}}
\newcommand{\mQ}{\mathbf{Q}}
\newcommand{\mR}{\mathbf{R}}
\newcommand{\mL}{\mathbf{L}}
\newcommand{\mS}{\mathbf{S}}
\newcommand{\mI}{\mathbf{I}}
\newcommand{\vP}{\mathbf{P}}

\DeclareMathOperator*{\med}{med}
\algrenewcommand\algorithmicrequire{\textbf{Input:}}
\algrenewcommand\algorithmicensure{\textbf{Output:}}
\algrenewcommand\algorithmiccomment[1]{\hfill\(\triangleright\)~{\footnotesize #1}}

\makeatletter
\newcommand{\linebreakand}{\end{@IEEEauthorhalign}\hfill\mbox{}\par
  \mbox{}\hfill\begin{@IEEEauthorhalign}}
\makeatother

\begin{document}

\title{Marker-Free Infrastructure-Based Localization of Multiple Ground
Robots with Two Stereo Depth Cameras}

\ifblind
\author{\IEEEauthorblockN{Anonymous Author(s)}
\IEEEauthorblockA{\textit{Affiliation withheld for double-blind review}}}
\else
\author{%
\IEEEauthorblockN{\fontsize{9}{11}\selectfont Muhammad Rizwan}
\IEEEauthorblockA{\fontsize{9}{11}\selectfont\textit{Artificial Intelligence Technology}\\
\textit{Centre (AITeC)}\\
Islamabad, Pakistan\\
rizwan00277@gmail.com}
\and
\IEEEauthorblockN{\fontsize{9}{11}\selectfont Muhammad Awais Khan}
\IEEEauthorblockA{\fontsize{9}{11}\selectfont\textit{Artificial Intelligence Technology}\\
\textit{Centre (AITeC)}\\
Islamabad, Pakistan\\
mawaiskhan0486@gmail.com}
\and
\IEEEauthorblockN{\fontsize{9}{11}\selectfont Muhammad Huzaifa Rahim Malik}
\IEEEauthorblockA{\fontsize{9}{11}\selectfont\textit{Artificial Intelligence Technology}\\
\textit{Centre (AITeC)}\\
Islamabad, Pakistan\\
huzaifarahim987@gmail.com}
\linebreakand
\IEEEauthorblockN{\fontsize{9}{11}\selectfont Muhammad Mohsin Razaqi}
\IEEEauthorblockA{\fontsize{9}{11}\selectfont\textit{Artificial Intelligence Technology}\\
\textit{Centre (AITeC)}\\
Islamabad, Pakistan\\
mmrazzaqi1996@gmail.com}
\and
\IEEEauthorblockN{\fontsize{9}{11}\selectfont Muhammad Ahmad Kamran}
\IEEEauthorblockA{\fontsize{9}{11}\selectfont\textit{Artificial Intelligence Technology}\\
\textit{Centre (AITeC)}\\
Islamabad, Pakistan\\
malik.ahmad@ncp.edu.pk}}
\fi

\newlength{\CRleft}\setlength{\CRleft}{0.63in}
\AddToShipoutPictureFG*{\AtPageLowerLeft{\put(\LenToUnit{\CRleft},\LenToUnit{0.22in}){%
  \parbox[b]{\dimexpr\paperwidth-2\CRleft\relax}{\fontsize{7.5}{9}\selectfont
  Accepted for publication in the Proceedings of ICACS 2027.
  \copyright~2027 IEEE. Personal use of this material is permitted. Permission
  from IEEE must be obtained for all other uses, in any current or future media,
  including reprinting/republishing this material for advertising or promotional
  purposes, creating new collective works, for resale or redistribution to servers
  or lists, or reuse of any copyrighted component of this work in other works.}}}}
\maketitle


\begin{abstract}
Accurate robot localization is essential for evaluating autonomous navigation and multi-robot coordination, yet many laboratory tracking systems require specialized camera installations or markers attached to each robot. This paper presents a marker-free localization and tracking system that uses two stereo depth cameras to monitor heterogeneous ground robots in an $8\times3$~m arena. The system detects robots in camera images, estimates their three-dimensional positions from stereo depth, maps these measurements to a common floor coordinate system, and combines observations from both cameras to maintain robot tracks. Measuring a robot's elevated body and treating the resulting point as a floor position introduces a height-dependent bias, which we derive geometrically and remove by projecting the measured points onto the calibrated floor plane. Across 68 parked-robot recordings at 34 floor locations, this correction reduces the mean localization error from 14.4~cm to 5.8~cm under leave-one-out calibration (jitter 0.3~cm), equal to a rigid 3-D calibration, and to 4.9~cm when a per-camera, per-class offset is removed. The live tracker kept a duplicate track near a parked robot in 23.5\,\% of steps; gating each camera to its calibrated range and merging close same-class tracks reduces this to 4.4\,\%. In four runs with a single moving robot, the robot was tracked in every step. The system operates at approximately 30 frames per second per camera.
\end{abstract}

\section{Introduction}

Experiments with robot fleets require a common metric reference for
the position of every robot.  On-board estimates from odometry or SLAM
\cite{cadena2016slam} can drift over time and are expressed in
robot-specific coordinate frames, making them unsuitable as independent
ground truth.  Optical motion-capture systems
\cite{merriaux2017vicon,furtado2019optitrack} provide millimeter-level
accuracy but require dedicated camera arrays and reflective markers,
while fiducial-based systems \cite{olson2011apriltag} require tags and
unobstructed views.  These requirements limit flexibility when working
with heterogeneous fleets whose robot platforms may change frequently.

This paper investigates a practical alternative using two commodity
stereo cameras without modifying the robots, targeting centimeter-level
localization accuracy.  Stereo or RGB-D people trackers \cite{harville2004stereo,munaro2016openptrack} detect targets
in a top-down view of the point cloud, where height is handled
implicitly.  The proposed pipeline detects robots in camera images and
samples stereo depth at each detection, so the height of the sampled
point must be handled explicitly.  Projecting a point onto the floor
plane is a standard operation; the contribution of this work lies in
its analysis and measurement in this setting.

The main contributions are as follows:
\begin{enumerate}
  \item A marker-free localization and tracking pipeline for
    heterogeneous ground robots using two stereo depth cameras, with
    cross-camera fusion and tracking performed in metric arena
    coordinates without relying on an appearance model.
  \item A geometric analysis of floor-plane affine calibration,
    including a consistency check against camera tilt and a closed-form
    characterization of height-induced bias.  Floor-plane projection
    reduces the mean error on robots from 14.4~cm to 5.8~cm and is
    compared with a rigid 3-D calibration and a residual-offset
    correction.
  \item An evaluation protocol using session-level detector splits and
    leave-one-out scoring of floor calibration marks, together with a
    log-based diagnosis and fix of duplicate tracks.
\end{enumerate}

The remainder of this paper is organized as follows.
\secref{sec:related} reviews related work, \secref{sec:system}
describes the hardware and software setup, \secref{sec:method} presents
the localization and tracking method, \secref{sec:exp} reports the
experimental results, and \secref{sec:conclusion} concludes the paper.

\section{Related Work}
\label{sec:related}

Robot testbeds usually obtain ground truth from markers.  The Robotarium
\cite{pickem2017robotarium} localizes its robots with an overhead camera
and fiducial markers, and the Duckietown Autolab \cite{tani2020autolab}
combines ceiling-mounted cameras with an AprilTag
\cite{olson2011apriltag} on every vehicle.  Our system removes the markers and relies on a learned detector instead.

In multi-object tracking, SORT \cite{bewley2016simple} combines Kalman
prediction \cite{kalman1960} with Hungarian assignment
\cite{kuhn1955hungarian} in the image plane.  DeepSORT
\cite{wojke2017simple} adds appearance embeddings, and ByteTrack
\cite{zhang2022bytetrack} also associates low-score boxes; all of them
associate image boxes.  We adopt the same predict--associate--update
structure but operate in metric floor coordinates, where a
constant-velocity model and a distance gate have a physical meaning and
a camera hand-off requires no re-identification.

In multi-camera tracking, probabilistic occupancy maps
\cite{fleuret2008multicamera} fuse calibrated views on a common ground
plane, and MVDet \cite{hou2020mvdet}, trained on WILDTRACK
\cite{chavdarova2018wildtrack}, learns such a map from several RGB views
but needs multi-view training data of the scene.  Cross-camera trackers
that rely on appearance re-identification cannot separate robots of one
class, because these are visually identical.  Closest to our setting,
Harville \cite{harville2004stereo} tracked people with a fixed stereo
camera in a plan view, and OpenPTrack \cite{munaro2016openptrack} tracks
people on a common ground plane with a calibrated network of RGB-D
sensors.  These systems find their targets in 3-D; we instead use an
image detector, which separates robot classes that look alike in depth,
and exploit metric depth from overlapping, calibrated views.

\section{System Overview}
\label{sec:system}

\begin{figure*}[t]
  \centering
  \resizebox{\textwidth}{!}{
\begin{tikzpicture}[
  x=1cm, y=1cm,
  font=\scriptsize,
  >={Latex[length=1.6mm,width=1.3mm]},
  base/.style={draw, rounded corners=2pt, line width=0.5pt, align=center,
               inner sep=1.5pt},
  cam/.style  ={base, fill=black!5,   draw=black!60},
  stage/.style={base, fill=blue!6,    draw=blue!45!black},
  fuse/.style ={base, fill=orange!10, draw=orange!60!black},
  trk/.style  ={base, fill=teal!8,    draw=teal!50!black},
  grp/.style  ={draw=black!35, dash pattern=on 3pt off 2pt,
                rounded corners=4pt, line width=0.5pt, fill=black!2},
  glab/.style ={font=\footnotesize\bfseries, text=black!65,
                anchor=south west, inner sep=1pt},
  tag/.style  ={font=\scriptsize, text=black!50, anchor=south east,
                inner sep=1pt},
  arr/.style  ={->, line width=0.6pt, draw=black!75},
]
\node[cam,   minimum width=2.0cm, text width=1.9cm, minimum height=1.4cm] (S1) at (1.00,0)
  {{\footnotesize\bfseries Camera 1}\\[1pt] ZED\,2i, HD720\\ NEURAL depth\\ image + cloud};
\node[stage, minimum width=2.0cm, text width=1.9cm, minimum height=1.4cm] (D1) at (3.35,0)
  {{\footnotesize\bfseries YOLOv8n}\\[1pt] robot / turtlebot\\ conf.\ $\ge 0.25$};
\node[stage, minimum width=2.1cm, text width=2.0cm, minimum height=1.4cm] (L1) at (5.75,0)
  {{\footnotesize\bfseries 3-D lifting}\\[1pt] $5{\times}5$ median\\ of point cloud\\ $\to(X_c,Y_c,Z_c)$};
\node[stage, minimum width=2.3cm, text width=2.2cm, minimum height=1.4cm] (F1) at (8.30,0)
  {{\footnotesize\bfseries Floor mapping}\\[1pt] plane projection (4)\\ affine map (2)\\ range gate};
\node[cam,   minimum width=2.0cm, text width=1.9cm, minimum height=0.85cm] (S2) at (1.00,-1.725)
  {{\footnotesize\bfseries Camera 2}\\[1pt] ZED\,2i, same settings};
\node[stage, minimum width=7.1cm, text width=7.0cm, minimum height=0.85cm] (P2) at (5.90,-1.725)
  {{\footnotesize\bfseries Detection $\rightarrow$ 3-D lifting $\rightarrow$ floor mapping}\\[1pt]
   same steps, with the calibration and range of Camera~2};
\node[tag] at (S1.north east) {III};
\node[tag] at (D1.north east) {IV-A};
\node[tag] at (L1.north east) {IV-B};
\node[tag] at (F1.north east) {IV-C};
\draw[arr] (S1) -- (D1);
\draw[arr] (D1) -- (L1);
\draw[arr] (L1) -- (F1);
\draw[arr] (S2) -- (P2);

\node[fuse, minimum width=2.2cm, text width=2.1cm, minimum height=2.85cm] (FU) at (11.35,-0.725)
  {{\footnotesize\bfseries Cross-camera}\\{\footnotesize\bfseries fusion}\\[3pt]
   Hungarian pairing,\\ same class,\\ $\le d_\mathrm{merge}{=}0.18$\,m\\[3pt]
   weights $\propto Z_c^{-4}$};
\node[trk, minimum width=2.7cm, text width=2.6cm, minimum height=0.72cm] (A) at (14.25,0.34)
  {{\footnotesize\bfseries Gated association}\\[1pt] $\chi^2_{2,0.99}{=}9.21$, $\le 0.6$\,m};
\node[trk, minimum width=2.7cm, text width=2.6cm, minimum height=0.72cm] (K) at (14.25,-0.58)
  {{\footnotesize\bfseries Kalman filter}\\[1pt] constant velocity};
\node[trk, minimum width=2.7cm, text width=2.6cm, minimum height=1.01cm] (M) at (14.25,-1.645)
  {{\footnotesize\bfseries Track management}\\[1pt]
   $n_\mathrm{init}{=}3$, $T_\mathrm{max}{=}4$\,s\\ same-class merge};
\node[tag] at (FU.north east) {IV-D};
\node[tag] at (A.north east)  {IV-E};

\draw[arr] (F1.east) -- (F1.east -| FU.west);
\draw[arr] (P2.east) -- (P2.east -| FU.west);
\draw[arr] (FU.east |- A.west) -- (A.west);
\draw[arr] (A) -- (K);
\draw[arr] (K) -- (M);
\draw[arr] (K.east) -- ++(0.25,0) coordinate (kk) -- (kk |- A.east) -- (A.east);
\node[font=\scriptsize, text=black!60, rotate=90, anchor=north, inner sep=1.5pt]
  at ($(kk)!0.5!(kk |- A.east)$) {predict};
\draw[arr] (M.east) -- ++(0.75,0) node[right, align=left, inner sep=1.5pt]
  {tracks\\ $(x,y,\ell,\mathrm{ID})$};

\begin{scope}[on background layer]
  \draw[grp] (-0.20,-2.35) rectangle (9.65,1.10);
  \draw[grp] (10.05,-2.35) rectangle (16.20,1.10);
\end{scope}
\node[glab] at (-0.20,1.12) {Per-camera threads (Algorithm~1)};
\node[glab] at (10.05,1.12) {Tracker thread (stepped on each new frame)};
\end{tikzpicture}}
  \caption{System architecture.  One thread per camera detects the robots, lifts each box center to 3-D, projects it onto the floor plane and maps it to arena coordinates (\algref{alg:localize}); the tracker thread, stepped on each new frame, fuses the detections of both cameras and updates the Kalman tracks.  Gray labels give the corresponding sections.}
  \label{fig:sysoverview}
\end{figure*}
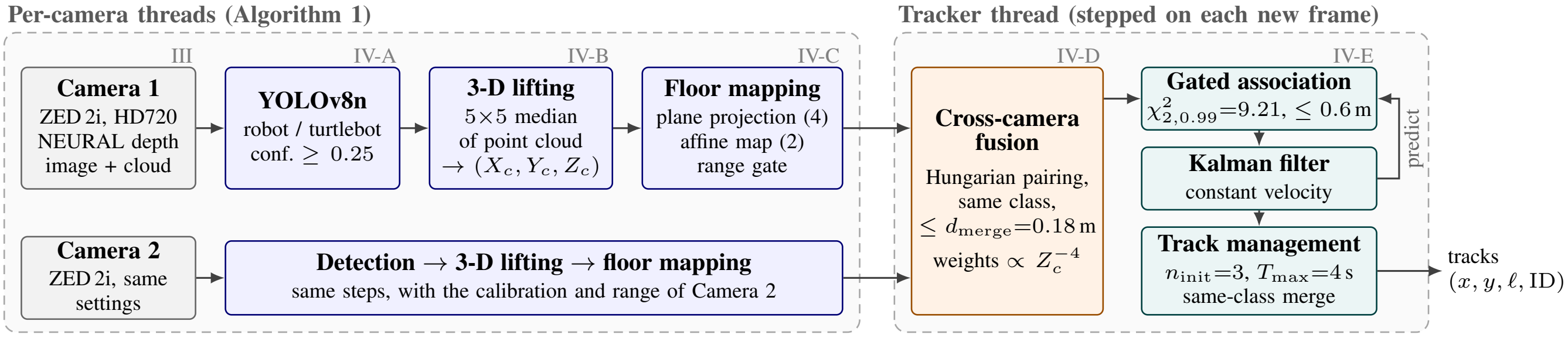

Two ZED~2i stereo cameras, Cam~1 and Cam~2, stand at the long edge of
the arena ($y<0$), 1.96\,m and 1.89\,m high and tilted 47.7$^\circ$ and
50.7$^\circ$ from the vertical (\secref{sec:calib}), and stream HD720
with NEURAL depth \cite{zed2ispec}.  Cam~1 is calibrated over
$x\in[0,4]$\,m and Cam~2 over $x\in[3,8]$\,m.  Passive stereo lets the cameras overlap without interference, and two cameras keep all calibration depths below 5.5\,m, which limits the depth error (\secref{sec:fusion}).  The arena hosts two identical
differential-drive robots and one TurtleBot~4.  A single Python
application on an RTX~4090 PC (\figref{fig:sysoverview}) runs one
thread per camera and a tracker thread.

\section{Method}
\label{sec:method}

\subsection{Detection}
\label{sec:yolo}

We fine-tune YOLOv8n \cite{ultralytics2023}, chosen for its low latency
on a shared GPU, from COCO weights on two classes, \texttt{robot}
(differential drive) and \texttt{turtlebot}.  The dataset has 1{,}586
images from five sessions (1{,}554 boxes, 77\,\% \texttt{robot}; 842 background frames).  Consecutive frames are near-duplicates, so we split
by session: 1{,}385 training, 67 validation and 134 test images, the
latter from a held-out session seen by both cameras.  Training uses
640\,px inputs, batch 16, up to 100 epochs with early stopping, and
AdamW; detections below confidence 0.25 are discarded.

\subsection{3-D Lifting}
\label{sec:depth}

For a box with center $(u,v)$ we read the camera-frame point
$\vP=(X_c,Y_c,Z_c)^\top$ from the SDK point cloud, which is obtained by
stereo triangulation.  A single pixel is frequently invalid or an
outlier on small, reflective robots, so we take the coordinate-wise
median over the finite points of a $(2r+1)\times(2r+1)$ patch with
$r=2$:
\begin{equation}
  \vP = \med_{|i|,|j|\le r} \vP(u+i,\,v+j).
  \label{eq:median}
\end{equation}
The median rejects invalid pixels and isolated outliers.  It does not
reduce noise by a factor of $\sqrt{25}$, because neighboring stereo
depths are strongly correlated.  Even so, the position jitter of a
parked robot averages only 0.3\,cm (\secref{sec:exploc}).

\subsection{Floor-Plane Calibration}
\label{sec:calib}

\begin{figure}[t]
  \centering
\begin{tikzpicture}[scale=0.77]
  \fill[gray!8] (0,0) rectangle (8,4);
  \fill[pattern=north east lines, pattern color=gray!45] (0,3) rectangle (8,4);
  \node[font=\tiny, fill=white, inner sep=1pt] at (4,3.5) {no correspondences: extrapolated};
  \fill[yellow!35] (3,0) rectangle (4,3);
  \node[font=\tiny, rotate=90] at (3.5,1.5) {calibrated overlap};
  \draw[gray!45, very thin] (0,0) grid (8,4);
  \draw[black, thick] (0,0) rectangle (8,4);
  \foreach \x in {0,...,8} \node[below, font=\tiny] at (\x,0) {\x};
  \foreach \y in {0,...,4} \node[left, font=\tiny] at (0,\y) {\y};
  \node[font=\scriptsize, anchor=west] at (8.15,0) {$x$ (m)};
  \node[font=\scriptsize, rotate=90] at (-0.75,2) {$y$ (m)};
  \draw[blue!75, fill=blue!75, fill opacity=0.35] (0.00,0.00) circle (0.075);
  \draw[blue!75, fill=blue!75, fill opacity=0.35] (0.00,1.00) circle (0.090);
  \draw[blue!75, fill=blue!75, fill opacity=0.35] (0.00,2.00) circle (0.085);
  \draw[blue!75, fill=blue!75, fill opacity=0.35] (1.00,0.00) circle (0.063);
  \draw[blue!75, fill=blue!75, fill opacity=0.35] (1.00,1.00) circle (0.059);
  \draw[blue!75, fill=blue!75, fill opacity=0.35] (1.00,3.00) circle (0.175);
  \draw[blue!75, fill=blue!75, fill opacity=0.35] (2.00,0.00) circle (0.070);
  \draw[blue!75, fill=blue!75, fill opacity=0.35] (2.00,1.00) circle (0.057);
  \draw[blue!75, fill=blue!75, fill opacity=0.35] (2.00,2.00) circle (0.071);
  \draw[blue!75, fill=blue!75, fill opacity=0.35] (2.00,3.00) circle (0.109);
  \draw[blue!75, fill=blue!75, fill opacity=0.35] (3.00,0.00) circle (0.097);
  \draw[blue!75, fill=blue!75, fill opacity=0.35] (3.00,1.00) circle (0.084);
  \draw[blue!75, fill=blue!75, fill opacity=0.35] (3.00,3.00) circle (0.086);
  \draw[blue!75, fill=blue!75, fill opacity=0.35] (4.00,0.00) circle (0.132);
  \draw[blue!75, fill=blue!75, fill opacity=0.35] (4.00,2.00) circle (0.112);
  \draw[blue!75, fill=blue!75, fill opacity=0.35] (4.00,3.00) circle (0.069);
  \node[regular polygon, regular polygon sides=3, rotate=180, draw=blue!75, fill=blue!75, inner sep=1.3pt] at (-0.86,-0.35) {};
  \node[font=\tiny, anchor=north, blue!75] at (-0.86,-0.57) {Cam~1, $h{=}1.96$\,m};
  \draw[red!75, thick] (4.00,0.00) +(-0.047,-0.047) -- +(0.047,0.047) +(-0.047,0.047) -- +(0.047,-0.047);
  \draw[red!75, thick] (4.00,1.00) +(-0.058,-0.058) -- +(0.058,0.058) +(-0.058,0.058) -- +(0.058,-0.058);
  \draw[red!75, thick] (4.00,2.00) +(-0.085,-0.085) -- +(0.085,0.085) +(-0.085,0.085) -- +(0.085,-0.085);
  \draw[red!75, thick] (4.00,3.00) +(-0.099,-0.099) -- +(0.099,0.099) +(-0.099,0.099) -- +(0.099,-0.099);
  \draw[red!75, thick] (3.00,3.00) +(-0.131,-0.131) -- +(0.131,0.131) +(-0.131,0.131) -- +(0.131,-0.131);
  \draw[red!75, thick] (5.00,0.00) +(-0.061,-0.061) -- +(0.061,0.061) +(-0.061,0.061) -- +(0.061,-0.061);
  \draw[red!75, thick] (5.00,2.00) +(-0.060,-0.060) -- +(0.060,0.060) +(-0.060,0.060) -- +(0.060,-0.060);
  \draw[red!75, thick] (5.00,3.00) +(-0.065,-0.065) -- +(0.065,0.065) +(-0.065,0.065) -- +(0.065,-0.065);
  \draw[red!75, thick] (6.00,0.00) +(-0.054,-0.054) -- +(0.054,0.054) +(-0.054,0.054) -- +(0.054,-0.054);
  \draw[red!75, thick] (6.00,1.00) +(-0.067,-0.067) -- +(0.067,0.067) +(-0.067,0.067) -- +(0.067,-0.067);
  \draw[red!75, thick] (6.00,2.00) +(-0.075,-0.075) -- +(0.075,0.075) +(-0.075,0.075) -- +(0.075,-0.075);
  \draw[red!75, thick] (6.00,3.00) +(-0.087,-0.087) -- +(0.087,0.087) +(-0.087,0.087) -- +(0.087,-0.087);
  \draw[red!75, thick] (7.00,0.00) +(-0.079,-0.079) -- +(0.079,0.079) +(-0.079,0.079) -- +(0.079,-0.079);
  \draw[red!75, thick] (7.00,1.00) +(-0.093,-0.093) -- +(0.093,0.093) +(-0.093,0.093) -- +(0.093,-0.093);
  \draw[red!75, thick] (7.00,2.00) +(-0.107,-0.107) -- +(0.107,0.107) +(-0.107,0.107) -- +(0.107,-0.107);
  \draw[red!75, thick] (7.00,3.00) +(-0.137,-0.137) -- +(0.137,0.137) +(-0.137,0.137) -- +(0.137,-0.137);
  \draw[red!75, thick] (8.00,0.00) +(-0.093,-0.093) -- +(0.093,0.093) +(-0.093,0.093) -- +(0.093,-0.093);
  \draw[red!75, thick] (8.00,1.00) +(-0.072,-0.072) -- +(0.072,0.072) +(-0.072,0.072) -- +(0.072,-0.072);
  \draw[red!75, thick] (8.00,2.00) +(-0.095,-0.095) -- +(0.095,0.095) +(-0.095,0.095) -- +(0.095,-0.095);
  \draw[red!75, thick] (8.00,3.00) +(-0.191,-0.191) -- +(0.191,0.191) +(-0.191,0.191) -- +(0.191,-0.191);
  \node[regular polygon, regular polygon sides=3, rotate=180, draw=red!75, fill=red!75, inner sep=1.3pt] at (3.69,-0.53) {};
  \node[font=\tiny, anchor=north, red!75] at (3.69,-0.74) {Cam~2, $h{=}1.89$\,m};
  \draw[blue!75, fill=blue!75, fill opacity=0.35] (5.0,-1.45) circle (0.09);
  \node[font=\tiny, anchor=west] at (5.15,-1.45) {Cam~1 (16)};
  \draw[red!75, thick] (6.75,-1.45) +(-0.09,-0.09) -- +(0.09,0.09) +(-0.09,0.09) -- +(0.09,-0.09);
  \node[font=\tiny, anchor=west] at (6.9,-1.45) {Cam~2 (20)};
  \node[font=\tiny, anchor=west] at (0,-1.45) {marker size $\propto$ leave-one-out error};
\end{tikzpicture}
  \caption{Calibration correspondences on the arena floor.  Marker size
    is proportional to each point's leave-one-out error.  Camera positions from the rigid fit, heights from the plane fit.}
  \label{fig:calib}
\end{figure}
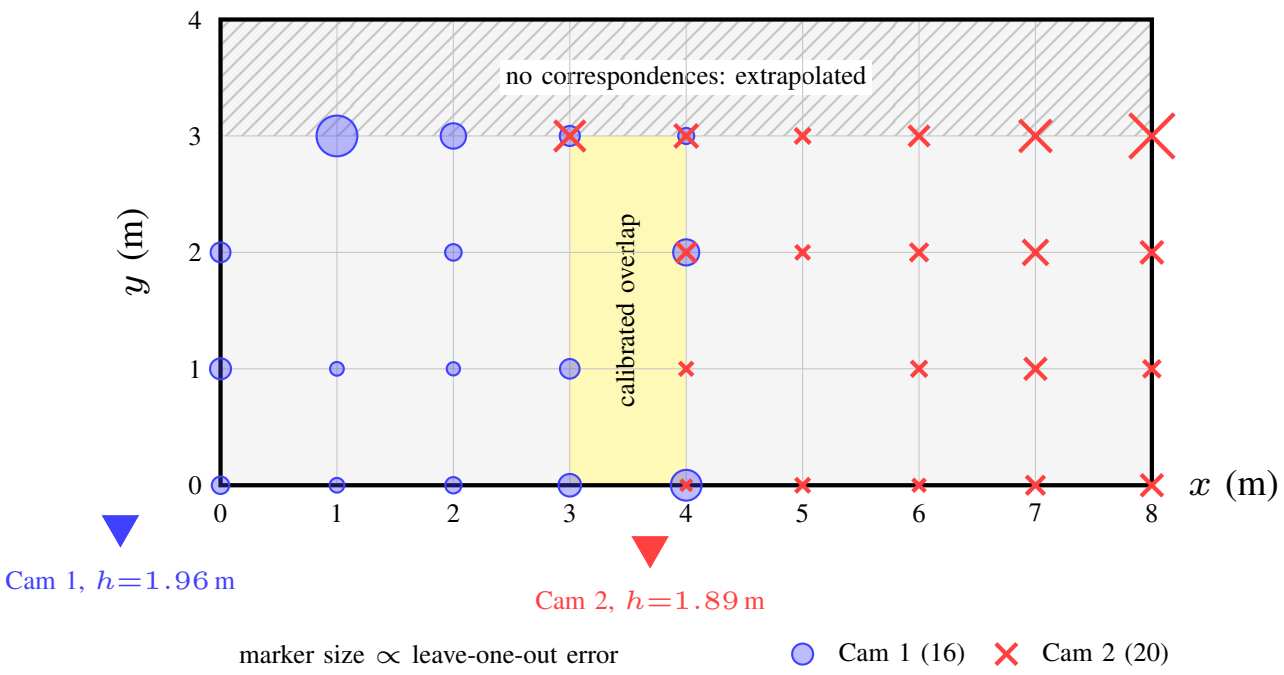

Because the optical axis is tilted, the floor is an oblique plane in
the camera frame.  For points constrained to one plane, $(X_c,Y_c)$
determines the point uniquely, and the map from $(X_c,Y_c)$ to arena
coordinates $\vp=(x_w,y_w)^\top$ is affine:
\begin{equation}
  \vp = \mL \begin{bmatrix} X_c \\ Y_c \end{bmatrix} + \vt,
  \qquad \mL\in\mathbb{R}^{2\times2},\ \vt\in\mathbb{R}^2 .
  \label{eq:affine}
\end{equation}
The relation holds only for points on the floor.  An operator places markers at surveyed floor positions
and clicks them in the live image, and the tool stores the
corresponding point-cloud value.  Cam~1 has $n=16$ and Cam~2 $n=20$
correspondences $\{(\vP_i,\vp_i)\}$, to which the six parameters of each camera are fitted by linear least squares.  Because residuals on the fitting points are optimistic, we also report the leave-one-out (LOO) error of each point under a fit to the remaining $n-1$ points (\tabref{tab:calib}).  The correspondences, and thus the evaluation, cover $y\in[0,3]$\,m (\figref{fig:calib}).

A plane fitted to each camera's calibration points (RMS distance
12.0\,mm and 8.8\,mm) yields the camera heights and tilts given in
\secref{sec:system}.  A camera tilted by $\theta$ foreshortens the
floor along the tilt direction by $\cos\theta$, which $\mL$ must undo.
The singular values of $\mL$ are $(1.50,1.01)$ for Cam~1 and
$(1.57,1.00)$ for Cam~2, in agreement with $1/\cos47.7^\circ=1.49$ and
$1/\cos50.7^\circ=1.58$, with unit scale in the orthogonal direction.

A 3-D rigid transform from $(X_c,Y_c,Z_c)$ to $(x_w,y_w,0)$, solved in
closed form \cite{kabsch1976}, also has six degrees of freedom and
cannot introduce unphysical shear.  On the floor markers its LOO error
is nevertheless higher (\tabref{tab:calib}), because the affine map can
absorb a small scale bias of the stereo depth, which a rigid transform
cannot.  Because it uses $Z_c$, the rigid transform also avoids the height bias derived below, and on the robots the two are equally accurate (\tabref{tab:loc}); we therefore retain the affine model.

The center of a detector box lies on the robot body, not on the floor.
A point at height $h$ above the footprint $\vp$ has camera coordinates
$\vP(\vp)+h\,\vn$, where $\vn$ is the unit floor normal in the camera
frame.  Because \eqref{eq:affine} uses only $(X_c,Y_c)$, the resulting
position error is
\begin{equation}
  \Delta\vp = h\,\mL\,\vn_{xy},
  \label{eq:hbias}
\end{equation}
i.e., linear in the height and independent of the position.  The
component $\vn_{xy}$ has length $\sin\theta$ and points along the tilt
direction, which $\mL$ stretches by $1/\cos\theta$, so
$\|\Delta\vp\|\approx h\tan\theta$.  The fitted $\mL$ and $\vn$ give
$\|\mL\vn_{xy}\|=1.11$ for Cam~1 and 1.22 for Cam~2, in agreement with
$\tan47.7^\circ=1.10$ and $\tan50.7^\circ=1.22$: every 10\,cm of height
shifts the estimate by 11--12\,cm, directed away from the camera.  The bias therefore differs between robot classes and between cameras, so the two cameras disagree on a robot in the overlap.  We remove the bias by
orthogonally projecting the measured point onto the fitted floor plane
before applying \eqref{eq:affine}:
\begin{equation}
  \vP' = \vP - \bigl((\vP-\vc)^\top\vn\bigr)\,\vn ,
  \label{eq:proj}
\end{equation}
where $(\vc,\vn)$ are the centroid and normal of the plane fitted to the
calibration points by singular value decomposition.  The correction
needs no robot-specific parameter.  It assumes that the sampled surface
point lies above the footprint center, which holds for the top surface;
for a side surface facing the camera, the projected point is displaced
toward the camera by at most the robot radius.

A depth-free homography from the bottom center of the box suits our oblique views poorly: the lowest image point lies on the near side of the footprint, the base is often occluded, and truncated boxes lose their bottom edge.  \algref{alg:localize} summarizes the per-camera
localization, including the range gate introduced in
\secref{sec:tracking}.

\begin{algorithm}[t]
  \caption{Per-camera localization}
  \label{alg:localize}
  \begin{algorithmic}[1]
    \Require image $I$, point cloud $\mathcal{P}$ of camera $k$;
             $(\mL_k,\vt_k)$; floor plane $(\vc_k,\vn_k)$; $r$; $\tau$;
             calibrated range $[x^k_{\min},x^k_{\max}]$, margin $m$
    \Ensure detections $\mathcal{D}^{(k)}=\{(\vp,\ell,Z_c)\}$
      \State $\mathcal{D}^{(k)}\gets\emptyset$
      \ForAll{$(b,\ell,s)\in$ \Call{YOLO}{$I$} with $s\ge\tau$}
        \State $\mathcal{S}\gets$ finite points of $\mathcal{P}$ in the
               $(2r{+}1)^2$ patch at the center of $b$
        \If{$\mathcal{S}=\emptyset$} \textbf{continue} \EndIf
        \State $\vP\gets\med(\mathcal{S})$;\;
               $\vP'\gets\vP-((\vP-\vc_k)^\top\vn_k)\,\vn_k$
        \State $\vp\gets\mL_k\,\vP'_{xy}+\vt_k$
        \If{$p_x\notin[x^k_{\min}-m,\,x^k_{\max}+m]$} \textbf{continue}
        \EndIf
        \State $\mathcal{D}^{(k)}\gets\mathcal{D}^{(k)}\cup
               \{(\vp,\ell,Z_c)\}$
      \EndFor
  \end{algorithmic}
\end{algorithm}

\subsection{Cross-Camera Fusion}
\label{sec:fusion}

Each camera yields detections $(\vp,\ell,Z_c)$ with arena position
$\vp$, class $\ell$ and depth $Z_c$.  The detections $i$ of Cam~1 and
$j$ of Cam~2 are paired by a Hungarian assignment
\cite{kuhn1955hungarian} on the cost
\begin{equation}
  C_{ij}=\begin{cases}
    \|\vp_i-\vp_j\| & \text{if } \ell_i=\ell_j,\
      \|\vp_i-\vp_j\|\le d_\mathrm{merge},\\
    \infty & \text{otherwise,}
  \end{cases}
  \label{eq:fusecost}
\end{equation}
with $d_\mathrm{merge}=0.18$\,m.  This value lies
above the typical disagreement of the two cameras on one robot (median
7--8\,cm, \secref{sec:expdup}) and below the center distance of two
same-class robots side by side, i.e., one robot width, about 0.34\,m
for both platforms (TurtleBot~4: $0.34\times0.34\times0.35$\,m).
Replays of the static log with other values (\tabref{tab:dmerge}) show
a trade-off: a larger $d_\mathrm{merge}$ fuses more disagreeing pairs,
which lowers the duplicate rate but raises the error in the overlap,
and 0.18\,m balances the two.

A matched pair is fused by inverse-variance weighting.  Stereo depth
error grows as $\sigma_Z\propto Z^2$ \cite{gallup2008variable}, so the
weight of camera $k$ is $w_k\propto Z_{c,k}^{-4}$ and the fused
position is $\vz_{ij}=(w_i\vp_i+w_j\vp_j)/(w_i+w_j)$; the nearer camera
dominates.  Unpaired detections pass through as single-camera
observations.

\subsection{Tracking in Arena Coordinates}
\label{sec:tracking}

Each track has the state $\vx=[x,y,\dot x,\dot y]^\top$ and a
constant-velocity Kalman filter \cite{kalman1960}
\begin{equation}
  \mF=\begin{bmatrix}\mI_2 & \Delta t\,\mI_2\\ \mathbf{0} & \mI_2\end{bmatrix},\quad
  \mQ=\sigma_a^2\begin{bmatrix}\tfrac{\Delta t^4}{4}\mI_2 &
      \tfrac{\Delta t^3}{2}\mI_2\\[2pt]
      \tfrac{\Delta t^3}{2}\mI_2 & \Delta t^2\mI_2\end{bmatrix},
  \label{eq:kf}
\end{equation}
with $\mH=[\mI_2\;\mathbf{0}]$.  The time step $\Delta t$ is the
difference between the image timestamps of successive tracker steps,
not a nominal frame period.  The process noise follows the discrete
white-noise-acceleration model with $\sigma_a=1.5$\,m\,s$^{-2}$, chosen
larger than the robots' accelerations so that sudden stops and turns
remain inside the gate.  The measurement noise is $\mR=\sigma_m^2\mI_2$
with $\sigma_m=0.05$\,m, about twice the LOO calibration error, to cover
residual depth error.  New tracks start with
$\mP_0=\mathrm{diag}(\sigma_m^2,\sigma_m^2,4,4)$, i.e., unknown
velocity.

Let $\boldsymbol{\nu}_{to}=\vz_o-\mH\hat{\vx}_t$ be the innovation of
observation $o$ with respect to the predicted track $t$, and
$\mS_t=\mH\mP_t\mH^\top+\mR$.  The pair is admissible only if both have
the same class, the squared Mahalanobis distance
$d^2_{to}=\boldsymbol{\nu}_{to}^\top\mS_t^{-1}\boldsymbol{\nu}_{to}$
satisfies $d^2_{to}\le\chi^2_{2,0.99}=9.21$, and the Euclidean distance
satisfies $\|\boldsymbol{\nu}_{to}\|\le d_\mathrm{gate}=0.6$\,m.  The
Hungarian algorithm minimizes $\sum d^2_{to}$ over admissible pairs.
The gate is generous compared with the inter-frame motion of a robot,
so genuine detections are rarely rejected.

A new track is tentative and becomes confirmed after
$n_\mathrm{init}=3$ hits; a tentative track is deleted at its first
miss, which suppresses ghost tracks caused by single false detections.
Only confirmed tracks are reported.  A confirmed track that is not
detected coasts on its prediction and keeps its identity for up to
$T_\mathrm{max}=4$\,s.

After the analysis of \secref{sec:expdup}, we added two rules that keep
one track per robot.  First, a range gate discards a detection whose
position lies more than $m=0.5$\,m outside the $x$-range of its
camera's calibration markers (\algref{alg:localize}).  Second, after
each step, a confirmed track that lies closer than $d_\mathrm{merge}$
to an older confirmed track of the same class is deleted.  The
experiments compare the tracker as published with and without these
two rules.

\section{Experiments}
\label{sec:exp}

The evaluation follows the error chain of the pipeline, from detection
through calibration and localization to tracking and runtime.

\subsection{Detection Accuracy}
\label{sec:expdet}

\begin{table}[t]
  \centering\footnotesize
  \caption{YOLOv8n detection on the held-out session}
  \label{tab:yolo}
  \setlength{\tabcolsep}{3pt}
  \begin{tabular}{lcccccc}
    \toprule
    \textbf{Test set} & \textbf{Img.} & \textbf{Boxes} & \textbf{P} &
      \textbf{R} & \textbf{mAP@.5} & \textbf{mAP@.5:.95} \\
    \midrule
    Held-out & 134 & 444 & 0.860 & 0.579 & 0.686 & 0.321 \\
    \quad Cam~1 only   &  75 & 262 & 0.885 & 0.473 & 0.635 & 0.293 \\
    \quad Cam~2 only   &  59 & 182 & 0.862 & 0.851 & 0.865 & 0.430 \\
    \quad class robot     & \multicolumn{2}{c}{354 boxes} & 0.880 & 0.802 & 0.841 & 0.376 \\
    \quad class turtlebot & \multicolumn{2}{c}{90 boxes}  & 0.839 & 0.356 & 0.532 & 0.267 \\
    \bottomrule
  \end{tabular}
\end{table}

\tabref{tab:yolo} reports detection performance on the held-out
session, overall, per camera and per class.  For reference, the same
configuration trained on a random frame-level split reports mAP@0.5 of
0.984 on its own validation set.  The two values are not measured on
the same test set, but the size of the gap to the session-level value
of 0.686 shows how strongly near-duplicate frames inflate a random
split.  Precision remains above 0.83 in every row, but recall drops,
mostly for the \texttt{turtlebot} class (recall 0.36), which has only
207 training boxes, and on Cam~1 (recall 0.47 versus 0.85 on Cam~2).
Two further folds, each holding out a different session, give mAP@0.5
of 0.75 and 0.92, so the mean over the three held-out sessions is 0.78.
Cam~1 is consistently harder (0.635 and 0.645 in the two folds that contain it) than Cam~2 (0.865--0.917).

\subsection{Calibration Accuracy}
\label{sec:expcal}

\begin{table}[t]
  \centering\footnotesize
  \caption{Calibration error in cm (RMS / max)}
  \label{tab:calib}
  \setlength{\tabcolsep}{4pt}
  \begin{tabular}{lccccc}
    \toprule
     & & \multicolumn{2}{c}{\textbf{Affine (used)}} &
         \multicolumn{2}{c}{\textbf{Rigid 3-D}} \\
    \cmidrule(lr){3-4}\cmidrule(lr){5-6}
    \textbf{Camera} & $n$ & in-sample & LOO & in-sample & LOO \\
    \midrule
    Cam~1 & 16 & 1.88 / 4.54 & 2.44 / 5.92 & 2.91 / 6.55 & 3.20 / 7.36 \\
    Cam~2 & 20 & 2.00 / 5.10 & 2.47 / 6.65 & 2.54 / 6.61 & 2.74 / 7.00 \\
    Both  & 36 & 1.95 / 5.10 & 2.45 / 6.65 & 2.71 / 6.61 & 2.96 / 7.36 \\
    \bottomrule
  \end{tabular}
\end{table}

\tabref{tab:calib} lists the calibration errors.  The LOO error exceeds
the in-sample error by about 0.5\,cm for both cameras, a modest gap for
six parameters fitted to 16--20 points.  The largest LOO errors occur
at the $y=3$\,m edge of the covered region, at $(1,3)$\,m for Cam~1
(5.9\,cm) and $(8,3)$\,m for Cam~2 (6.6\,cm), which indicates that the
error grows toward the uncovered strip $y>3$\,m.

\subsection{Localization Accuracy of Parked Robots}
\label{sec:exploc}

Each robot class was parked, one robot at a time, on the whole-meter
marks from $(0,0)$ to $(8,3)$\,m, and the live system logged 10\,s per
mark.  Two marks hidden by obstacles were skipped, leaving 34 marks and
68 recordings, made four months after the detector was trained and not
used in training.  Because 31 marks are also calibration markers, each
mark is scored with a leave-one-out calibration: it is removed from the
correspondences, the affine map and the floor plane are refitted, and
the logged detections are replayed through a fresh tracker.  In every
step the track nearest to the mark is taken; we report the error of the
mean estimate and the jitter, i.e., the RMS spread about that mean.

\begin{table}[t]
  \centering\footnotesize
  \caption{Static localization error (cm), mean over recordings of the
    error of the mean estimate, leave-one-out calibration}
  \label{tab:loc}
  \setlength{\tabcolsep}{2.5pt}
  \begin{tabular}{lcccccc}
    \toprule
    & & \multicolumn{2}{c}{\textbf{Affine}} & \textbf{Rigid} &
      \textbf{Affine} & \\
    \textbf{Region} & \textbf{Marks} & \textbf{raw} & \textbf{proj.} &
      \textbf{3-D} & \textbf{+offset} & \textbf{Jitter} \\
    \midrule
    Cam~1 only ($x<3$)     & 11 & 14.0 & 6.5 & 6.4 & 4.8 & 0.1 \\
    Overlap ($3\le x\le4$) & 8  & 14.6 & 6.2 & 6.0 & 4.8 & 0.3 \\
    Cam~2 only ($x>4$)     & 15 & 14.6 & 5.0 & 5.2 & 5.1 & 0.5 \\
    \midrule
    Robot                  & 34 & 11.1 & 5.4 & 5.4 & 4.8 & 0.3 \\
    TurtleBot              & 34 & 17.7 & 6.1 & 6.1 & 5.1 & 0.3 \\
    All recordings         & 34 & 14.4 & 5.8 & 5.8 & 4.9 & 0.3 \\
    \bottomrule
  \end{tabular}
\end{table}

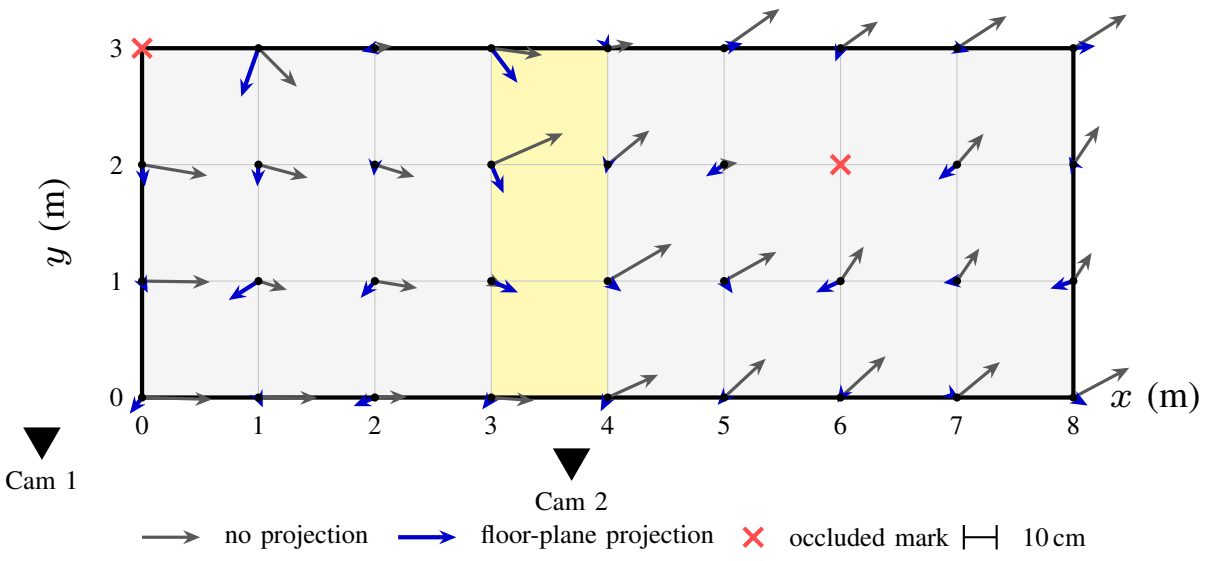
\begin{figure}[t]
  \centering
\begin{tikzpicture}[scale=0.77, >={Stealth[length=3.2pt, width=2.6pt]}]
  \fill[gray!8] (0,0) rectangle (8,3);
  \fill[yellow!35] (3,0) rectangle (4,3);
  \draw[gray!45, very thin] (0,0) grid (8,3);
  \draw[black, thick] (0,0) rectangle (8,3);
  \foreach \x in {0,...,8} \node[below, font=\tiny] at (\x,0) {\x};
  \foreach \y in {0,...,3} \node[left, font=\tiny] at (0,\y) {\y};
  \node[font=\scriptsize, anchor=west] at (8.15,0) {$x$ (m)};
  \node[font=\scriptsize, rotate=90] at (-0.75,1.5) {$y$ (m)};
  \draw[->, gray!70!black, semithick] (0.00,0.00) -- ++(0.603,-0.016);
  \draw[->, blue!80!black, thick] (0.00,0.00) -- ++(-0.106,-0.140);
  \fill[black] (0.00,0.00) circle (0.035);
  \draw[->, gray!70!black, semithick] (0.00,1.00) -- ++(0.584,-0.008);
  \draw[->, blue!80!black, thick] (0.00,1.00) -- ++(0.049,-0.101);
  \fill[black] (0.00,1.00) circle (0.035);
  \draw[->, gray!70!black, semithick] (0.00,2.00) -- ++(0.561,-0.094);
  \draw[->, blue!80!black, thick] (0.00,2.00) -- ++(0.024,-0.188);
  \fill[black] (0.00,2.00) circle (0.035);
  \draw[->, gray!70!black, semithick] (1.00,0.00) -- ++(0.506,-0.004);
  \draw[->, blue!80!black, thick] (1.00,0.00) -- ++(0.038,-0.086);
  \fill[black] (1.00,0.00) circle (0.035);
  \draw[->, gray!70!black, semithick] (1.00,1.00) -- ++(0.245,-0.075);
  \draw[->, blue!80!black, thick] (1.00,1.00) -- ++(-0.256,-0.163);
  \fill[black] (1.00,1.00) circle (0.035);
  \draw[->, gray!70!black, semithick] (1.00,2.00) -- ++(0.424,-0.113);
  \draw[->, blue!80!black, thick] (1.00,2.00) -- ++(-0.009,-0.188);
  \fill[black] (1.00,2.00) circle (0.035);
  \draw[->, gray!70!black, semithick] (1.00,3.00) -- ++(0.330,-0.331);
  \draw[->, blue!80!black, thick] (1.00,3.00) -- ++(-0.148,-0.417);
  \fill[black] (1.00,3.00) circle (0.035);
  \draw[->, gray!70!black, semithick] (2.00,0.00) -- ++(0.276,0.006);
  \draw[->, blue!80!black, thick] (2.00,0.00) -- ++(-0.183,-0.074);
  \fill[black] (2.00,0.00) circle (0.035);
  \draw[->, gray!70!black, semithick] (2.00,1.00) -- ++(0.365,-0.060);
  \draw[->, blue!80!black, thick] (2.00,1.00) -- ++(-0.122,-0.145);
  \fill[black] (2.00,1.00) circle (0.035);
  \draw[->, gray!70!black, semithick] (2.00,2.00) -- ++(0.341,-0.105);
  \draw[->, blue!80!black, thick] (2.00,2.00) -- ++(-0.009,-0.097);
  \fill[black] (2.00,2.00) circle (0.035);
  \draw[->, gray!70!black, semithick] (2.00,3.00) -- ++(0.149,0.019);
  \draw[->, blue!80!black, thick] (2.00,3.00) -- ++(-0.115,-0.027);
  \fill[black] (2.00,3.00) circle (0.035);
  \draw[->, gray!70!black, semithick] (3.00,0.00) -- ++(0.366,-0.026);
  \draw[->, blue!80!black, thick] (3.00,0.00) -- ++(-0.078,-0.103);
  \fill[black] (3.00,0.00) circle (0.035);
  \draw[->, gray!70!black, semithick] (3.00,1.00) -- ++(0.108,-0.054);
  \draw[->, blue!80!black, thick] (3.00,1.00) -- ++(0.230,-0.098);
  \fill[black] (3.00,1.00) circle (0.035);
  \draw[->, gray!70!black, semithick] (3.00,2.00) -- ++(0.617,0.269);
  \draw[->, blue!80!black, thick] (3.00,2.00) -- ++(0.106,-0.247);
  \fill[black] (3.00,2.00) circle (0.035);
  \draw[->, gray!70!black, semithick] (3.00,3.00) -- ++(0.438,-0.059);
  \draw[->, blue!80!black, thick] (3.00,3.00) -- ++(0.225,-0.298);
  \fill[black] (3.00,3.00) circle (0.035);
  \draw[->, gray!70!black, semithick] (4.00,0.00) -- ++(0.433,0.196);
  \draw[->, blue!80!black, thick] (4.00,0.00) -- ++(-0.061,-0.120);
  \fill[black] (4.00,0.00) circle (0.035);
  \draw[->, gray!70!black, semithick] (4.00,1.00) -- ++(0.551,0.321);
  \draw[->, blue!80!black, thick] (4.00,1.00) -- ++(0.118,-0.090);
  \fill[black] (4.00,1.00) circle (0.035);
  \draw[->, gray!70!black, semithick] (4.00,2.00) -- ++(0.359,0.294);
  \draw[->, blue!80!black, thick] (4.00,2.00) -- ++(-0.018,-0.079);
  \fill[black] (4.00,2.00) circle (0.035);
  \draw[->, gray!70!black, semithick] (4.00,3.00) -- ++(0.224,0.042);
  \draw[->, blue!80!black, thick] (4.00,3.00) -- ++(0.016,-0.035);
  \fill[black] (4.00,3.00) circle (0.035);
  \draw[->, gray!70!black, semithick] (5.00,0.00) -- ++(0.358,0.333);
  \draw[->, blue!80!black, thick] (5.00,0.00) -- ++(-0.057,-0.064);
  \fill[black] (5.00,0.00) circle (0.035);
  \draw[->, gray!70!black, semithick] (5.00,1.00) -- ++(0.450,0.251);
  \draw[->, blue!80!black, thick] (5.00,1.00) -- ++(0.074,-0.106);
  \fill[black] (5.00,1.00) circle (0.035);
  \draw[->, gray!70!black, semithick] (5.00,2.00) -- ++(0.116,0.015);
  \draw[->, blue!80!black, thick] (5.00,2.00) -- ++(-0.157,-0.101);
  \fill[black] (5.00,2.00) circle (0.035);
  \draw[->, gray!70!black, semithick] (5.00,3.00) -- ++(0.477,0.338);
  \draw[->, blue!80!black, thick] (5.00,3.00) -- ++(0.160,0.042);
  \fill[black] (5.00,3.00) circle (0.035);
  \draw[->, gray!70!black, semithick] (6.00,0.00) -- ++(0.388,0.355);
  \draw[->, blue!80!black, thick] (6.00,0.00) -- ++(-0.028,-0.043);
  \fill[black] (6.00,0.00) circle (0.035);
  \draw[->, gray!70!black, semithick] (6.00,1.00) -- ++(0.199,0.297);
  \draw[->, blue!80!black, thick] (6.00,1.00) -- ++(-0.211,-0.097);
  \fill[black] (6.00,1.00) circle (0.035);
  \draw[->, gray!70!black, semithick] (6.00,3.00) -- ++(0.322,0.230);
  \draw[->, blue!80!black, thick] (6.00,3.00) -- ++(-0.045,-0.115);
  \fill[black] (6.00,3.00) circle (0.035);
  \draw[->, gray!70!black, semithick] (7.00,0.00) -- ++(0.370,0.305);
  \draw[->, blue!80!black, thick] (7.00,0.00) -- ++(0.026,-0.016);
  \fill[black] (7.00,0.00) circle (0.035);
  \draw[->, gray!70!black, semithick] (7.00,1.00) -- ++(0.192,0.281);
  \draw[->, blue!80!black, thick] (7.00,1.00) -- ++(-0.117,-0.015);
  \fill[black] (7.00,1.00) circle (0.035);
  \draw[->, gray!70!black, semithick] (7.00,2.00) -- ++(0.229,0.266);
  \draw[->, blue!80!black, thick] (7.00,2.00) -- ++(-0.161,-0.129);
  \fill[black] (7.00,2.00) circle (0.035);
  \draw[->, gray!70!black, semithick] (7.00,3.00) -- ++(0.427,0.277);
  \draw[->, blue!80!black, thick] (7.00,3.00) -- ++(0.106,-0.030);
  \fill[black] (7.00,3.00) circle (0.035);
  \draw[->, gray!70!black, semithick] (8.00,0.00) -- ++(0.481,0.256);
  \draw[->, blue!80!black, thick] (8.00,0.00) -- ++(0.123,-0.069);
  \fill[black] (8.00,0.00) circle (0.035);
  \draw[->, gray!70!black, semithick] (8.00,1.00) -- ++(0.157,0.243);
  \draw[->, blue!80!black, thick] (8.00,1.00) -- ++(-0.199,-0.065);
  \fill[black] (8.00,1.00) circle (0.035);
  \draw[->, gray!70!black, semithick] (8.00,2.00) -- ++(0.223,0.333);
  \draw[->, blue!80!black, thick] (8.00,2.00) -- ++(-0.038,0.070);
  \fill[black] (8.00,2.00) circle (0.035);
  \draw[->, gray!70!black, semithick] (8.00,3.00) -- ++(0.458,0.289);
  \draw[->, blue!80!black, thick] (8.00,3.00) -- ++(0.190,0.019);
  \fill[black] (8.00,3.00) circle (0.035);
  \draw[red!70, thick] (0,3) +(-0.08,-0.08) -- +(0.08,0.08) +(-0.08,0.08) -- +(0.08,-0.08);
  \draw[red!70, thick] (6,2) +(-0.08,-0.08) -- +(0.08,0.08) +(-0.08,0.08) -- +(0.08,-0.08);
  \node[regular polygon, regular polygon sides=3, rotate=180, draw=black, fill=black, inner sep=1.3pt] at (-0.86,-0.35) {};
  \node[font=\tiny, anchor=north] at (-0.86,-0.47) {Cam~1};
  \node[regular polygon, regular polygon sides=3, rotate=180, draw=black, fill=black, inner sep=1.3pt] at (3.69,-0.53) {};
  \node[font=\tiny, anchor=north] at (3.69,-0.65) {Cam~2};
  \draw[->, gray!70!black, semithick] (0,-1.2) -- ++(0.5,0);
  \node[font=\tiny, anchor=west] at (0.55,-1.2) {no projection};
  \draw[->, blue!80!black, thick] (2.2,-1.2) -- ++(0.5,0);
  \node[font=\tiny, anchor=west] at (2.75,-1.2) {floor-plane projection};
  \draw[red!70, thick] (5.25,-1.2) +(-0.08,-0.08) -- +(0.08,0.08) +(-0.08,0.08) -- +(0.08,-0.08);
  \node[font=\tiny, anchor=west] at (5.4,-1.2) {occluded mark};
  \draw[|-|, thin] (7.05,-1.2) -- ++(0.30,0);
  \node[font=\tiny, anchor=west] at (7.40,-1.2) {10\,cm};
\end{tikzpicture}
  \caption{Mean error vector of the parked robots at each mark (both
    classes, LOO calibration, arrows scaled $3\times$).  Without
    projection (gray) the estimate is pushed away from the observing
    camera, as \eqref{eq:hbias} predicts; floor projection (blue)
    removes this component.  Shaded: calibrated overlap.}
  \label{fig:static}
\end{figure}

Floor-plane projection reduces the mean error over all 68 recordings
from 14.4 to 5.8\,cm (median 4.9\,cm, maximum 15.8\,cm;
\tabref{tab:loc}), the same as the rigid 3-D calibration.  Without
projection the taller TurtleBot is worse than the differential-drive
robot (17.7 vs.\ 11.1\,cm) and the errors point away from the camera
(\figref{fig:static}); with projection the classes differ by only
0.7\,cm.  The LOO and full-calibration errors are almost equal (5.77
vs.\ 5.74\,cm), and the three marks that are not calibration markers
give 6.6\,cm, so the calibration does not overfit.  Most of the ten recordings above 10\,cm lie in the $y=3$\,m row and the $x=3$\,m column, at
the borders of the calibrated region.

\begin{figure}[t]
  \centering
  \includegraphics[width=\columnwidth]{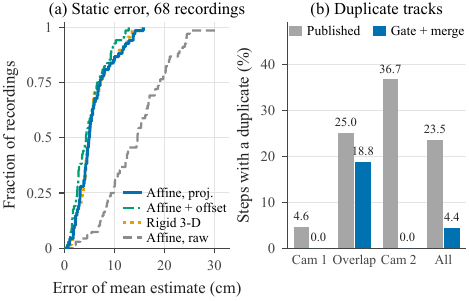}
  \caption{(a) Cumulative distribution of the error of the mean
    estimate over the 68 parked-robot recordings (LOO calibration) for
    the four localization variants of \tabref{tab:loc}.  (b) Steps with
    a duplicate track per region, published tracker vs.\ range gate and
    track merging (\secref{sec:expdup}).}
  \label{fig:ablation}
\end{figure}

After projection, a common offset of $-3.3$\,cm in $y$ remains, pointing
toward the observing camera in every region, as the side-surface case
of \secref{sec:calib} predicts.  Estimating this offset per camera and
class from the \emph{other} marks only and subtracting it reduces the
mean error to 4.9\,cm (maximum 12.9\,cm).  \figref{fig:ablation}a shows
that the three height-corrected variants are close, with 80\,\% of the
recordings below about 8\,cm, whereas the raw affine map has a median of
14.6\,cm.  The jitter is at most 1.1\,cm, and the detector found the
parked robot in 89.5--99.8\,\% of the frames of each camera and class.

\subsection{Cross-Camera Consistency and Duplicate Tracks}
\label{sec:expdup}

The live log also shows how often a \emph{second} confirmed track
exists within 0.5\,m of a parked robot: in 23.5\,\% of the 21{,}262
tracker steps (Cam~1 region 4.6\,\%, overlap 25.0\,\%, Cam~2 region
36.7\,\%) and throughout 16 of the 68 recordings.  Scoring this farther
track instead of the nearest raises the mean error from 5.5 to
7.3\,cm.

\begin{figure}[t]
  \centering
  \includegraphics[width=\columnwidth]{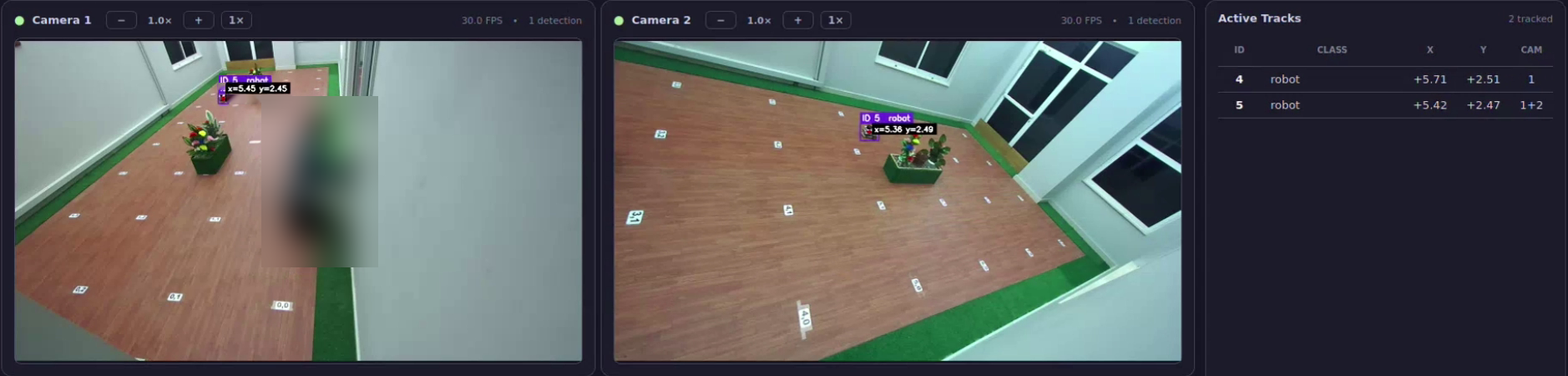}
  \caption{Live GUI of the published tracker during a hand-off from
    Cam~1 to Cam~2.  Both cameras detect the robot at $x\approx5.4$\,m,
    outside Cam~1's calibrated range.  The fused track (ID~5, cameras
    1+2) coexists with a duplicate (ID~4, Cam~1 only), the failure
    analyzed in \secref{sec:expdup} and removed by the range gate.  A
    bystander is blurred.}
  \label{fig:qual}
\end{figure}

The detector returns a single box for the parked robot in 99\,\% of
Cam~1 frames and in all Cam~2 frames.  In 99.8\,\% of the duplicate
steps, one of the two tracks was last updated by Cam~1 alone, which in
the Cam~2 region operates beyond its calibrated range
(\figref{fig:qual}).  The two cameras, however, differ by more than
$d_\mathrm{merge}$ in only 5.7\,\% of the Cam~2-region frames (24.9\,\% in the overlap; median 8.4 and 7.1\,cm), far less often than duplicates occur.  Three split observations in a row ($n_\mathrm{init}=3$) confirm a Cam~1-only track; when the
cameras agree, it coasts for up to $T_\mathrm{max}=4$\,s and is
re-acquired at the next split, so a transient disagreement becomes persistent.

\begin{table}[t]
  \centering\footnotesize
  \caption{Duplicate tracks, continuous replay of the static log.  Dup.:
    steps with a second track within 0.5\,m; whole: recordings
    duplicated throughout; mean error (cm) of the nearest / farther track}
  \label{tab:ablation}
  \setlength{\tabcolsep}{4pt}
  \begin{tabular}{lcccc}
    \toprule
    \textbf{Tracker} & \textbf{Dup.\,\%} & \textbf{Whole} &
      \textbf{Nearest} & \textbf{Farther} \\
    \midrule
    As published (= live)      & 23.5 & 16 & 5.5 & 7.3 \\
    Fused $\mR/2$              & 23.5 & 16 & 5.5 & 7.3 \\
    Range gate                 &  8.8 &  6 & 5.7 & 6.2 \\
    Track merge                &  6.3 &  4 & 5.8 & 6.5 \\
    Gate + merge               &  4.4 &  3 & 5.8 & 6.2 \\
    \bottomrule
  \end{tabular}
\end{table}

Replaying the logged detections through the unchanged tracker
reproduces the live log exactly (\tabref{tab:ablation}), so the two
rules of \secref{sec:tracking} can be tested on the same data.  The
range gate reduces duplicates in the Cam~2 region from 36.7 to
3.3\,\%, and track merging removes those in the Cam~1 region
(\figref{fig:ablation}b).  Together they reduce duplicates from 23.5 to
4.4\,\% and the farther-track error from 7.3 to 6.2\,cm, at a cost of
0.3\,cm for the nearest track; margins of 0.25 and 1.0\,m give the same
result.  The remaining duplicates are more than $d_\mathrm{merge}$
apart.

\begin{table}[t]
  \centering\footnotesize
  \caption{Sensitivity to the fusion distance $d_\mathrm{merge}$ (replay
    of the static log).  Error in cm; duplicates in \% of steps; last
    three columns with range gate and track merging}
  \label{tab:dmerge}
  \setlength{\tabcolsep}{3pt}
  \begin{tabular}{ccccccc}
    \toprule
    & \multicolumn{2}{c}{\textbf{LOO error}} & \textbf{Dup.} &
      \multicolumn{3}{c}{\textbf{Gate + merge}} \\
    \cmidrule(lr){2-3}\cmidrule(lr){5-7}
    $d_\mathrm{merge}$ (m) & All & Overlap & publ. & Dup. & Nearest & Farther \\
    \midrule
    0.12          & 5.6 & 5.5 & 30.9 & 7.3 & 5.7 & 6.2 \\
    \textbf{0.18} & 5.8 & 6.2 & 23.5 & 4.4 & 5.8 & 6.2 \\
    0.25          & 6.0 & 7.0 & 19.1 & 0.0 & 6.0 & 6.0 \\
    \bottomrule
  \end{tabular}
\end{table}

\subsection{Single Moving Robot}
\label{sec:expmove}

One robot at a time was teleoperated along the $y=0$ line, each class
once with stops of at least 3\,s at every whole-meter mark and once at a
steady speed: four runs, 12{,}871 tracker steps (413\,s), median speed
0.20--0.25\,m/s.  In replay with the published and gate + merge trackers (\tabref{tab:ablation}), the robot had a confirmed track in every step.  A
second same-class track lay within 0.5\,m of the line in 49.7\,\% of the
steps with the published tracker and in 4.0\,\% with range gate and
merging.  With either tracker, the first ID was kept to the end in three
of four runs; in the steady TurtleBot run, a false track of the other
class also appeared in 8.6\,\% of the steps.  At the stops, the mean
error was 8.9\,cm (published) and 8.4\,cm (gate and merge), including
the error of placing the robot by hand; while driving, the published
track stayed on average 4.5\,cm from the line, including the steering
error (95\,\% below 10.9\,cm).

\subsection{Runtime and Scalability}
\label{sec:expfps}

On the 37-minute live log of the static experiment (69{,}082 tracker
steps), the cameras ran at 29.9 and 29.8\,FPS and the tracker at
31.2\,Hz; the longest step interval, 70.3\,ms, skipped at most one
frame.  The detector, including pre- and post-processing, took a median
of 4.1\,ms on the RTX~4090 (95th percentile 7.9\,ms).  Shared by both
cameras at 30\,FPS, it is busy about 25\,\% of the time, so detector
time, not tracking, limits the number of cameras per GPU.

\subsection{Limitations and Deployment}
\label{sec:qual}

The study covers one arena, two cameras, three robots and one
calibration ($y\le3$\,m); lighting, occlusion and other robot types were
not varied, and the moving runs had no ground truth during motion.  A
moved camera must be recalibrated, the parameters were set by hand, and
the homography alternative was not evaluated.  Detector generalization
to unseen sessions is the weakest part (\secref{sec:expdet}).

Larger floors need one calibration per added camera, a multi-camera
clustering instead of the pairwise assignment of \secref{sec:fusion},
and labeled images, but no per-robot parameter, for each new robot
type.

\section{Conclusion}
\label{sec:conclusion}

This paper presented a marker-free system for localizing and tracking
heterogeneous ground robots with two stereo depth cameras in an
$8\times3$~m arena, integrating detection, stereo depth, floor-plane
calibration, cross-camera fusion, and motion-based tracking.

A key contribution is the geometric analysis and correction of
height-induced localization bias.  Projecting measured points onto the
calibrated floor plane reduced the mean error of parked robots from
14.4~cm to 5.8~cm under leave-one-out calibration, equal to a rigid
3-D calibration, with a calibration RMS error of 2.45~cm and about 30
frames per second per camera.  Gating each camera to its calibrated
range and merging same-class tracks reduced duplicate tracks from 23.5
to 4.4\,\% of steps for parked robots and from 49.7 to 4.0\,\% for a
single moving robot, which was tracked in every step.

Future work will
evaluate several moving robots against ground truth, extend the
calibration and detector training data, and add identity cues for
similar robots.

\section*{Acknowledgment}
Claude (Anthropic) was used for language editing, proofreading, \LaTeX{}
formatting, and assistance with code implementation.  All AI-assisted
outputs were reviewed and verified by the authors, who take full
responsibility for the manuscript, methodology, and results.

\balance
\bibliographystyle{IEEEtran}
\bibliography{references}

\end{document}